\documentclass[table]{article}

\usepackage{arxiv}

\usepackage{amsmath}

\usepackage[utf8]{inputenc} 
\usepackage[T1]{fontenc}    
\usepackage{hyperref}       
\usepackage{url}            
\usepackage{booktabs}       
\usepackage{amsfonts}       
\usepackage{nicefrac}       
\usepackage{microtype}      
\usepackage{cleveref}       
\usepackage{graphicx}
\usepackage[numbers, square, sort&compress]{natbib} 
\usepackage{doi} 

\usepackage{tikz}
\usetikzlibrary{fadings}
\usepackage{tcolorbox}
\usepackage{mathtools}
\usepackage{amsthm}
\usepackage{bbm}
\usepackage{bm}
\usepackage{tabularx}
\usepackage{threeparttable}
\usepackage{makecell}
\usepackage{multirow}
\usepackage{booktabs}
\usepackage{subcaption}
\usepackage{flushend}
\usepackage{dirtytalk}
\usepackage{xcolor}
\usepackage{circuitikz}
\usepackage{amsmath}
\usepackage{algorithm}
\usepackage{algorithmic}
\usepackage{enumitem}
\usepackage{hyperref}

\usetikzlibrary{arrows.meta,positioning,fit,shapes.geometric,calc}

\definecolor{ubblue}{HTML}{004E9F}   
\definecolor{ubyellow}{HTML}{FCBA00} 
\definecolor{ubgrey}{HTML}{909085}   

\definecolor{tolblue}{HTML}{4477AA}
\definecolor{tolred}{HTML}{EE6677}
\definecolor{tolgreen}{HTML}{228833}
\definecolor{tolyellow}{HTML}{CCBB44}
\definecolor{tolcyan}{HTML}{66CCEE}
\definecolor{tolpurple}{HTML}{AA3377}
\definecolor{tolgrey}{HTML}{BBBBBB}

\title{Evaluating the Stability of Feature Attributions Beyond F$_\text{1}$ Scores in Dry Bean Variety Classification}

\date{}

\usepackage{authblk}

\author[1]{%
	Shahriar Khan
}
\author[1,2]{%
	Tobias Deu{\ss}er\thanks{\texttt{tdeusser@uni-bonn.de}, ORCID-ID: 0000-0003-4685-0847}%
}
\author[1,2]{%
	Lorenz Sparrenberg
}
\author[3]{%
	Maurice G{\"u}nder
}
\author[1,2,3]{%
	Rafet Sifa
}

\affil[1]{University of Bonn, Bonn, Germany}
\affil[2]{Lamarr-Institute for Machine Learning and Artificial Intelligence, Bonn, Germany}
\affil[3]{Fraunhofer IAIS, Sankt Augustin, Germany}

\renewcommand{\headeright}{}
\renewcommand{\undertitle}{}
\renewcommand{\shorttitle}{Evaluating the Stability of Feature Attributions Beyond F$_\text{1}$ Scores in Dry Bean Variety Classification}

\hypersetup{
pdftitle={Evaluating the Stability of Feature Attributions Beyond F1 Scores in Dry Bean Variety Classification},
pdfsubject={cs.AI},
pdfauthor={Shahriar Khan, Tobias Deu{\ss}er, Lorenz Sparrenberg, Maurice Günder, Rafet Sifa},
pdfkeywords={explainable artificial intelligence, explanation stability, seed classification, machine learning in agriculture},
}

\begin{document}
\maketitle
\begin{abstract}
Machine learning systems that identify seed varieties from morphological measurements are increasingly used to support seed certification and grain sorting, and post-hoc explanation methods such as SHAP and LIME are the usual way to make their decisions inspectable. An explanation is only useful to an inspector or breeder, however, if it does not change when nothing relevant has changed. We study how stable SHAP and LIME explanations are on the Dry Bean dataset, a seven-variety benchmark of 13,543 beans described by 16 shape features. Four model families (logistic regression, decision tree, random forest, and a multi-layer perceptron) are each trained with ten seeds on a fixed split, and 3,200 local explanations of 40 test beans are compared along five axes of variation: training seed, nearby inputs, sample group, explanation method, and model family. All models reach a Macro-F$_\text{1}$ between 0.912 and 0.934, yet their explanations are far less consistent than their accuracy. Retraining the same model changes on average one of the five most important features. Two model families explaining the \emph{same} bean share fewer top-5 features (0.475) than one model explaining two \emph{unrelated} beans (0.521), and grouping highly correlated size features does not remove this gap. The most accurate model, the MLP, has the least stable explanations, and explanations are least stable precisely for the Sira and Dermason beans, which account for 43--45\% of all misclassifications. We conclude that explanation stability must be evaluated separately from accuracy, against explicit baselines, before explanations are used in agricultural decision support.
\end{abstract}

\section{Introduction}

Seed quality is a primary determinant of crop yield, and the market value of a seed lot depends on its varietal purity. Separating varieties by hand is slow and error-prone, which has motivated computer-vision systems that photograph individual grains, extract morphological measurements, and classify the variety with machine learning \cite{koklu2020drybean}. The Dry Bean dataset of Koklu and Ozkan \cite{koklu2020drybean} is a widely used benchmark for this task: images of 13,611 beans from seven registered varieties were reduced to 16 shape features, and standard classifiers reach accuracies above 90\% \cite{koklu2020drybean,mukherjee2025smote,ardeshirifar2024drybean}. Classification of this kind is one instance of a broader adoption of machine learning in agriculture \cite{liakos2018agri,nawaz2026aiagriculturesurveydeep,ahmed2026intersection}, which ranges from seed and grain inspection like these to disease-severity estimation from UAV imagery \cite{guender2025sugarvit}.

Accuracy is not the only requirement in practice. A seed inspector who rejects a lot, or a breeder who wants to know which shape traits separate two varieties, needs to know \emph{why} a model decides as it does. Post-hoc explanation methods provide this: LIME fits a local surrogate around a single prediction \cite{ribeiro2016lime}, and SHAP attributes the prediction to features through Shapley values \cite{lundberg2017shap}. Both are routinely used to interpret agricultural models \cite{ryo2022agri,pai2025explainable,dhotre2026explainable}.

An explanation is only actionable if it is stable. If retraining the same model with a different seed, or switching to an equally accurate model, names a different set of decisive traits for the same bean, then the explanation describes the model run rather than the bean. Prior work has shown that explanations can change under small input perturbations \cite{alvarez2018robustness}, under repeated runs of a stochastic explainer \cite{visani2022lime}, between explainers \cite{krishna2024disagreement}, between model classes \cite{salih2025perspective}, and under retraining \cite{lin2025shap}. This is expected from a statistical point of view: many models fit the same data equally well \cite{breiman2001two,fisher2019all,3692070.3693812}, and models that are indistinguishable on held-out data can still differ in what they rely on \cite{damour2022underspecification}. These sources of variation are, however, mostly studied one at a time \cite{10.1007/978-3-030-89188-6_24,laberge2023partial}, and predominantly on credit or medical data. 

\begin{figure}[t]
\centering
\includegraphics[width=.66\columnwidth]{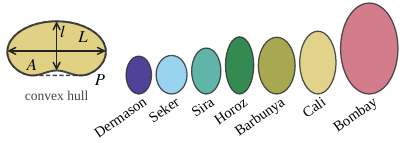}
\caption{What the classifiers see. Left: schematic of a segmented bean with the base measurements behind the 16 features, i.e.\ area $A$, perimeter $P$, major and minor axis length $L$ and $l$, and the convex hull (dashed); the remaining features are derived from these, e.g.\ aspect ratio $L/l$ and roundness $4\pi A/P^2$. Right: the seven varieties drawn to scale as ellipses with their mean major and minor axis length in image pixels. The public dataset contains only the extracted features, not the images themselves.}
\label{fig:beans}
\end{figure}

In this paper we measure all of them in one controlled setting on the Dry Bean dataset, in which every bean is represented by a small set of size and shape measurements (Fig.~\ref{fig:beans}). Our contributions are:

\begin{itemize}
\item \textbf{A multi-source stability study.} Four model families, ten training seeds on a fixed split, two explainers and 40 test beans yield 3,200 local explanations. We compare them along five axes (seed, nearest neighbor, sample group, explainer, model family) with one common metric, top-5 feature overlap.

\item \textbf{Reference baselines that make overlap interpretable.} We report every agreement score against the overlap of random feature sets, of random explanation pairs, and of explanations of unrelated beans under the same model. Against these baselines, cross-model agreement for the same bean is lower than same-model agreement for unrelated beans.

\item \textbf{Diagnostics of where the instability comes from.} A deterministic model serves as a built-in control for the explainer's own sampling noise. Changes in the predicted class account for only 3.5\% of seed comparisons. Grouping strongly correlated features does not close the gap between model families. Instability concentrates on the Sira--Dermason boundary, where most classification errors occur.
\end{itemize}

\section{Related Work}

\subsection{Post-hoc Explanation Methods}

Surveys organize explanation methods by whether they are local or global, model-specific or model-agnostic, and intrinsic or post-hoc \cite{guidotti2018survey,arrieta2020xai}. LIME \cite{ribeiro2016lime} explains a single prediction by sampling perturbations around the instance and fitting a sparse linear surrogate to the model's outputs on them. SHAP \cite{lundberg2017shap} assigns each feature its Shapley value with respect to a background distribution. It can be computed exactly for linear models and, in polynomial time, for tree ensembles \cite{lundberg2020trees}, while Kernel SHAP approximates it for arbitrary models by sampling feature coalitions. Both methods are model-agnostic in principle, but the estimator actually used, and its randomness, differs by model class. This matters for stability, as we show in Section~\ref{sec:seed}.

\subsection{Robustness, Stability and Disagreement}

Alvarez-Melis and Jaakkola argue that similar inputs should receive similar explanations and show that common explainers violate this \cite{alvarez2018robustness}. Visani et al. show that repeated LIME runs on the same instance select different features and propose stability indices for it \cite{visani2022lime}. Adebayo et al. demonstrate that visually plausible explanations can be insensitive to the model they claim to explain \cite{adebayo2018sanity}, and OpenXAI argues for quantitative evaluation of faithfulness and robustness instead of visual inspection \cite{agarwal2022openxai}. Krishna et al. formalize the \emph{disagreement problem} between explainers using top-$k$ feature agreement and rank-based measures, which we adopt \cite{krishna2024disagreement}. Salih et al. show that SHAP and LIME rankings depend on the underlying model and are affected by correlated features \cite{salih2025perspective}. Correlation is a known difficulty for Shapley-based attribution in general, because standard estimators evaluate the model on feature combinations that do not occur in the data \cite{aas2021dependent}.

Closest to our work are studies of retraining. Lin and Wang train XGBoost credit-default models with different seeds and find that the top SHAP features are stable while mid-ranked features fluctuate \cite{lin2025shap}. From a broader perspective, the \emph{Rashomon effect} \cite{breiman2001two} and work on model classes with equal performance \cite{fisher2019all} and on underspecification \cite{damour2022underspecification} establish that equally accurate models need not agree on why they are accurate.

\subsection{Machine Learning and XAI for Seed Classification}

Koklu and Ozkan introduced the Dry Bean dataset together with a computer-vision acquisition pipeline and reported accuracies of 87--93\% for MLP, SVM, $k$-NN and decision trees \cite{koklu2020drybean}. Follow-up work has largely focused on accuracy, using gradient boosting, SVMs and ensembles \cite{ardeshirifar2024drybean}. Ryo surveys XAI for agricultural data analysis and illustrates how permutation importance, partial dependence and LIME can support agronomic interpretation \cite{ryo2022agri}. 

Beyond beans, recent seed classification work on rice \cite{koklu2021classification} and chickpea \cite{ulu2025smart} follows the same pattern, relying on deep convolutional networks and reporting accuracy without examining what the models base their decisions on.

\subsection{Positioning of this Work}

We do not propose a new explanation method. We contribute a controlled measurement of how much SHAP and LIME explanations change across five sources of variation within one agricultural classification task, together with the baselines and diagnostics needed to interpret those changes. The study is deliberately small and fully reproducible, so that each number can be traced back to a specific comparison.

\section{Methodology}

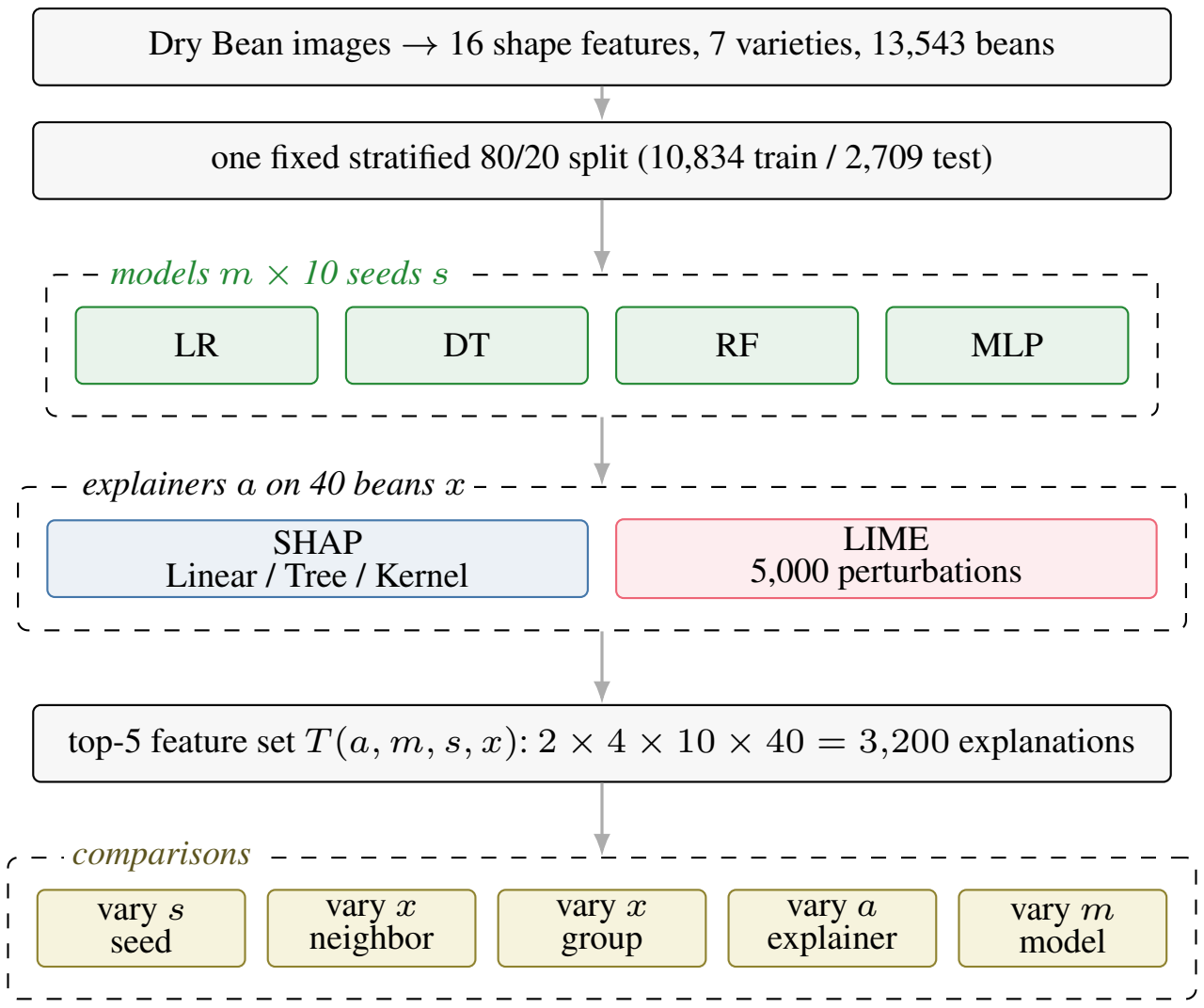
\begin{figure}[t]
\centering
\begin{tikzpicture}[
  font=\scriptsize,
  box/.style={draw, rounded corners=1.5pt, align=center,
              minimum height=5.4mm, inner xsep=3pt, inner ysep=1.6pt},
  wide/.style={box, minimum width=80mm, fill=gray!6},
  mdl/.style={box, minimum width=17mm, fill=tolgreen!10, draw=tolgreen},
  shp/.style={box, minimum width=38mm, fill=tolblue!10, draw=tolblue},
  lme/.style={box, minimum width=38mm, fill=tolred!12, draw=tolred},
  cmp/.style={box, minimum width=14.6mm, fill=tolyellow!18, draw=tolyellow!70!black},
  grp/.style={draw, dashed, rounded corners=2pt, inner xsep=2mm, inner ysep=2.2mm},
  tag/.style={fill=white, inner xsep=1.5pt, inner ysep=0.5pt, font=\scriptsize\itshape},
  ar/.style={-{Latex[length=1.6mm]}, gray!65, semithick},
]
\def\ax{0mm}

\node[wide] (data) at (\ax,0)
      {Dry Bean images $\rightarrow$ 16 shape features, 7 varieties, 13{,}543 beans};
\node[wide] (split) at (\ax,-8mm)
      {one fixed stratified 80/20 split (10{,}834 train / 2{,}709 test)};

\node[mdl] (lr)  at (\ax-28.5mm,-21mm) {LR};
\node[mdl] (dt)  at (\ax-9.5mm,-21mm)  {DT};
\node[mdl] (rf)  at (\ax+9.5mm,-21mm)  {RF};
\node[mdl] (mlp) at (\ax+28.5mm,-21mm) {MLP};
\node[grp, fit=(lr)(mlp)] (mbox) {};
\node[tag, text=tolgreen, anchor=west] at ([xshift=4mm]mbox.north west) {models $m$ $\times$ 10 seeds $s$};

\node[shp] (shap) at (\ax-20mm,-36mm) {SHAP\\[-1.5pt] Linear / Tree / Kernel};
\node[lme] (lime) at (\ax+20mm,-36mm) {LIME\\[-1.5pt] 5{,}000 perturbations};
\node[grp, fit=(shap)(lime)] (ebox) {};
\node[tag, anchor=west] at ([xshift=4mm]ebox.north west) {explainers $a$ on 40 beans $x$};

\node[wide] (sets) at (\ax,-49mm)
      {top-5 feature set $T(a,m,s,x)$:\ $2\times4\times10\times40 = 3{,}200$ explanations};

\node[cmp] (c1) at (\ax-32.4mm,-62mm) {vary $s$\\[-1.5pt] seed};
\node[cmp] (c2) at (\ax-16.2mm,-62mm) {vary $x$\\[-1.5pt] neighbor};
\node[cmp] (c3) at (\ax,-62mm)        {vary $x$\\[-1.5pt] group};
\node[cmp] (c4) at (\ax+16.2mm,-62mm) {vary $a$\\[-1.5pt] explainer};
\node[cmp] (c5) at (\ax+32.4mm,-62mm) {vary $m$\\[-1.5pt] model};
\node[grp, fit=(c1)(c5)] (cbox) {};
\node[tag, text=tolyellow!45!black, anchor=west] at ([xshift=4mm]cbox.north west) {comparisons};

\draw[ar] (data.south)  -- (split.north);
\draw[ar] (split.south) -- (mbox.north);
\draw[ar] (mbox.south)  -- (ebox.north);
\draw[ar] (ebox.south)  -- (sets.north);
\draw[ar] (sets.south)  -- (cbox.north);
\end{tikzpicture}
\caption{Experimental design. Every explanation is indexed by explainer $a$, model $m$, seed $s$ and bean $x$. Each of the five comparison families changes exactly one index and holds the others fixed.}
\label{fig:design}
\end{figure}

Fig.~\ref{fig:design} summarizes the experimental design. All four model families are trained with ten seeds on the same fixed split, and SHAP and LIME then explain the same 40 test beans for every trained model, which yields 3,200 local explanations, each reduced to its five most important features. The five comparison families each vary exactly one of the four indices (explainer, model, seed or bean) while holding the other three fixed, so that any difference between two explanations can be traced back to a single source of variation.

\subsection{Data}
\label{sec:data}

The Dry Bean dataset \cite{koklu2020drybean} contains 13,611 beans of seven registered Turkish varieties. Each bean is described by 16 features extracted from its segmented image (Fig.~\ref{fig:beans}). Twelve are dimensional (area, perimeter, major and minor axis length, aspect ratio, eccentricity, convex area, equivalent diameter, extent, solidity, roundness, compactness) and four are shape factors. There are no missing values. We remove 68 exact duplicate rows, leaving 13,543 beans, and split them once into a stratified 80/20 train/test partition (10,834/2,709). This split is held fixed for all experiments, so that every model is trained and evaluated on identical data. A standard scaler is fitted on the training set only. 

Many of the features are measurements of the same physical quantity. Area and convex area correlate at $r=0.9999$, perimeter and equivalent diameter at $0.991$, and aspect ratio and compactness at $-0.988$. We use this structure in Section~\ref{sec:baselines}.

\begin{table}[t]
\centering
\caption{Varieties, split sizes and per-class F$_\text{1}$ (mean over ten seeds). Sira is the hardest class for every model; Bombay is separated perfectly.}
\label{tab:data}
\footnotesize
\setlength{\tabcolsep}{4pt}
\begin{tabular}{l r r c c c c}
    \toprule
    Variety & Train & Test & LR & DT & RF & MLP \\
    \midrule
    Barbunya & 1{,}057 & 265 & 0.908 & 0.895 & 0.909 & 0.911 \\
    \rowcolor{gray!10}Bombay & 418 & 104 & 1.000 & 1.000 & 1.000 & 0.998 \\
    Cali & 1{,}304 & 326 & 0.926 & 0.911 & 0.929 & 0.933 \\
    \rowcolor{gray!10}Dermason & 2{,}837 & 709 & 0.917 & 0.892 & 0.915 & 0.921 \\
    Horoz & 1{,}488 & 372 & 0.954 & 0.940 & 0.953 & 0.957 \\
    \rowcolor{gray!10}Seker & 1{,}621 & 406 & 0.936 & 0.921 & 0.945 & 0.946 \\
    Sira & 2{,}109 & 527 & 0.871 & 0.823 & 0.860 & 0.875 \\
    \bottomrule
\end{tabular}

\end{table}

\subsection{Models and Training Protocol}

We use four model families with different inductive biases: multinomial logistic regression (LR) as a linear baseline, a decision tree (DT), a random forest (RF) of 200 trees, and a multi-layer perceptron (MLP) with two hidden layers LR and MLP receive standardized inputs; the tree models receive raw features. Table~\ref{tab:setup} lists all settings.

Each model is trained ten times with the model seed $s \in \{1,\dots,10\}$ while data, split and hyperparameters are unchanged. The seed therefore isolates training randomness: weight initialization and mini-batch order for the MLP, bootstrap samples and feature subsampling for the RF, and tie-breaking between equally good splits for the DT. 

\begin{table}[t]
\centering
\caption{Training and explanation settings, shared across all seeds.}
\label{tab:setup}
\footnotesize
\setlength{\tabcolsep}{4pt}
\begin{tabular}{l l}
    \toprule
    Component & Setting \\
    \midrule
    Split & stratified 80/20, fixed (\texttt{random\_state}=42) \\
    \rowcolor{gray!10}Model seeds & $s \in \{1,\dots,10\}$, split and data fixed \\
    LR & standardized input, \texttt{max\_iter}=1000 \\
    \rowcolor{gray!10}DT & raw input, scikit-learn defaults \\
    RF & raw input, 200 trees \\
    \rowcolor{gray!10}MLP & standardized input, $(64,32)$ ReLU, Adam, \\
    \rowcolor{gray!10} & $\alpha{=}10^{-4}$, early stopping (patience 20) \\
    SHAP & Linear (LR), Tree (DT, RF), Kernel (MLP) \\
    \rowcolor{gray!10}SHAP background & 100 training rows (LR, DT, RF), 50 (MLP) \\
    Kernel SHAP samples & 100 coalitions per explanation \\
    \rowcolor{gray!10}LIME & 5{,}000 perturbations, discretized features \\
    Explained output & class predicted by the explained model \\
    \rowcolor{gray!10}Local / global top-$k$ & 5 / 10 \\
    \bottomrule
\end{tabular}

\end{table}

\subsection{Explanations}

SHAP is computed with the estimator appropriate for each model: the exact linear explainer for LR, exact Tree SHAP for DT and RF \cite{lundberg2020trees}, and Kernel SHAP for the MLP. LIME uses the tabular explainer with discretized continuous features and 5,000 perturbation samples. Both explainers receive the same input representation as the model they explain. Each explanation refers to the class that the explained model predicts for the bean. A local explanation is reduced to its top-5 feature set $T$, ranked by absolute SHAP value or absolute LIME weight.

Local explanations were computed for 40 test beans rather than the full test set, because Kernel SHAP and LIME over four models and ten seeds are expensive. The beans were selected from the seed-1 predictions of all four models to cover easy cases and the dominant confusions (Section~\ref{sec:performance}): correctly classified Bombay (2), Dermason (7) and Sira (8) beans, and Dermason predicted as Sira (8), Sira predicted as Dermason (8), and Barbunya predicted as Cali (7). Up to three beans per group and model were drawn, duplicates were removed, and the set was capped at 40. The same 40 beans are used in every comparison. The sample is therefore purposive and over-represents difficult cases; it is not a random sample of the test set.

\subsection{Comparison Families}

Let $e=(a,m,s,x)$ index an explanation by explainer $a$, model $m$, seed $s$ and bean $x$, and let $T(e)$ be its top-$k$ set with $k=5$. The primary agreement measure between two explanations is top-$k$ overlap \cite{krishna2024disagreement},
\begin{equation}
\text{O@}k(e,e') = \frac{|T(e) \cap T(e')|}{k},
\end{equation}
complemented by the Jaccard index $J = |T \cap T'| / |T \cup T'|$. O@5 has a direct reading: $1-\text{O@}5$ is the share of the five named features that changes. We form five families of pairs, each varying exactly one index (Fig.~\ref{fig:design}):

\begin{enumerate}
\item \textbf{Seed:} same $a,m,x$, two different seeds (45 seed pairs per $a,m,x$).
\item \textbf{Nearest neighbor:} same $a,m,s$; $x$ is compared with the selected bean closest to it in standardized feature space.
\item \textbf{Sample group:} same $a,m,s$, two beans from the same selection group.
\item \textbf{Explainer:} same $m,s,x$, SHAP versus LIME.
\item \textbf{Model family:} same $a,s,x$, two different models.
\end{enumerate}

Global stability is measured separately on seed-wise rankings of mean absolute attribution over the 40 beans, using Spearman correlation and top-10 overlap.

\subsection{Reference Baselines and Redundant Features}
\label{sec:baselines}

A raw overlap of, say, 0.5 is hard to interpret without knowing what would be obtained by chance. We therefore report three baselines. (i) \emph{Random top-5 sets}: two independent uniformly random 5-subsets of 16 features share $k^2/d = 25/16$ features in expectation, i.e.\ O@5 $=0.3125$. (ii) \emph{Random explanation pairs}: two explanations drawn at random from all 3,200, which reflects how often popular features co-occur regardless of bean, model or explainer. (iii) \emph{Same model, unrelated bean}: two different selected beans under the same $a,m,s$, which measures how much any two beans share under one model. Baseline (iii) is the natural reference for cross-model agreement. If two models agree less about one bean than one model agrees with itself about two different beans, the explanation is determined more by the model than by the bean.

To test whether disagreement merely reflects substitution between redundant measurements \cite{salih2025perspective,aas2021dependent}, we group features by single-linkage clustering at $|r|\ge0.95$. This yields a \emph{size} group (area, perimeter, major and minor axis length, convex area, equivalent diameter), an \emph{elongation} group (aspect ratio, eccentricity, compactness, shape factor~3), and six singletons. We then recompute the Jaccard index on the sets of groups touched by each top-5 list ($J_{\text{group}}$).

\subsection{Explainer Randomness}
\label{sec:noise}

Two of the explainers are themselves stochastic. A single LIME explainer object per model was reused across all ten seeds, so its random number generator advances between seeds and each seed's explanations use a different perturbation sample. Kernel SHAP for the MLP draws 100 coalitions per explanation, a small budget at which sampling-based Shapley estimates are known to be noisy \cite{guender2024bodypart}, and its random stream is not reset between seeds either. Seed comparisons for LIME, and for SHAP on the MLP, therefore measure retraining variability \emph{plus} explainer sampling variability. Linear and Tree SHAP are exact, so for LR, DT and RF the SHAP seed comparisons isolate retraining. Because LR is deterministic, its LIME seed overlap measures LIME's sampling noise alone, which gives us an empirical noise floor.

\section{Experiments and Results}

All results are computed on the fixed test split. Stability scores are means over all pairs of a family; $n$ gives the number of pairs.

\subsection{Predictive Performance}
\label{sec:performance}

\begin{table}[t]
\centering
\caption{Macro-F$_\text{1}$ (mean\,$\pm$\,std over ten seeds), mean top-5 overlap of local explanations across seed pairs, and SHAP--LIME top-5 agreement. LR is deterministic: its SHAP value confirms identical models, and its LIME value is LIME's own sampling noise.}
\label{tab:perf}
\footnotesize
\setlength{\tabcolsep}{3.4pt}
\begin{tabular}{l c c c c}
    \toprule
    Model & Macro-F$_\text{1}$ & Seed (SHAP) & Seed (LIME) & SHAP--LIME \\
    \midrule
    LR & 0.930\,$\pm$\,0.000 & 1.000 & 0.785 & 0.662 \\
    \rowcolor{gray!10}DT & 0.912\,$\pm$\,0.001 & 0.786 & 0.616 & 0.583 \\
    RF & 0.930\,$\pm$\,0.001 & 0.783 & 0.813 & 0.604 \\
    \rowcolor{gray!10}MLP & 0.934\,$\pm$\,0.003 & 0.572 & 0.680 & 0.543 \\
    \bottomrule
\end{tabular}

\end{table}

All four models perform well and close to each other (Table~\ref{tab:perf}). The MLP is best with a Macro-F$_\text{1}$ of 0.934, LR and RF follow at 0.930, and DT is lowest at 0.912. Seed variation in accuracy is negligible: the largest standard deviation, for the MLP, is 0.003. These figures match those reported by Koklu and Ozkan \cite{koklu2020drybean}.

The per-class results in Table~\ref{tab:data} show that errors are far from uniform. Bombay is never confused, while Sira is the hardest class for every model (F$_\text{1}$ 0.823--0.875). The dominant error is confusion between Dermason and Sira in both directions, which accounts for 43--45\% of all misclassifications of every model, followed by Barbunya predicted as Cali. These are exactly the cases in which an inspector would most want an explanation, which is why they are over-represented among the 40 explained beans.

On accuracy alone, the four models are interchangeable. The rest of this section asks whether their explanations are as well.

\subsection{How Stable Are Explanations Overall?}

\begin{table}[t]
\centering
\caption{Agreement of local top-5 explanations for each comparison family (upper block) and for three reference baselines (lower block). $J_{\text{group}}$ is computed after merging features that correlate at $|r|\ge0.95$.}
\label{tab:conditions}
\footnotesize
\setlength{\tabcolsep}{3pt}
\begin{tabular}{l c c c r}
    \toprule
    Comparison & Overlap@5 & $J_{\text{feat}}$ & $J_{\text{group}}$ & $n$ \\
    \midrule
    Same model, other seed & 0.754\,$\pm$\,0.200 & 0.646 & 0.769 & 14{,}400 \\
    \rowcolor{gray!10}Nearest selected neighbour & 0.671\,$\pm$\,0.228 & 0.550 & 0.650 & 3{,}200 \\
    Same sample group & 0.622\,$\pm$\,0.229 & 0.492 & 0.599 & 10{,}160 \\
    \rowcolor{gray!10}SHAP vs.\ LIME & 0.598\,$\pm$\,0.204 & 0.458 & 0.553 & 1{,}600 \\
    Other model family & 0.475\,$\pm$\,0.211 & 0.338 & 0.487 & 4{,}800 \\
    \midrule
    \textit{Same model, unrelated sample} & 0.521\,$\pm$\,0.219 & 0.384 & 0.492 & 62{,}400 \\
    \rowcolor{gray!10}\textit{Random explanation pair} & 0.444\,$\pm$\,0.203 & 0.309 & 0.445 & 100{,}000 \\
    \textit{Random top-5 sets} & 0.312\,$\pm$\,0.178 & 0.199 & 0.441 & -- \\
    \bottomrule
\end{tabular}

\end{table}

\begin{figure}[t]
\centering
\includegraphics[width=.5\columnwidth]{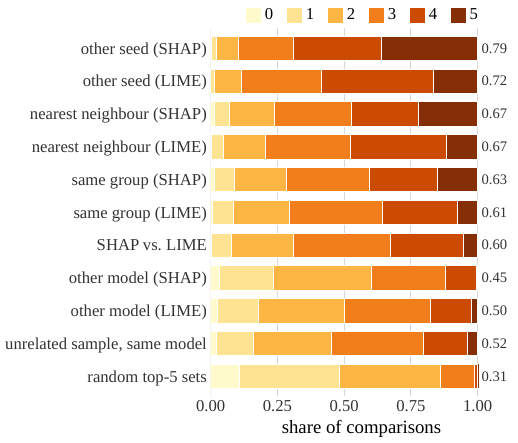}
\caption{Distribution of the number of shared top-5 features (0--5, legend) per comparison family and explainer, with mean O@5 on the right. The two bottom bars are reference baselines: two unrelated beans under the same model, and two uniformly random feature sets. Values are those of Table~\ref{tab:conditions}.}
\label{fig:distribution}
\end{figure}

Table~\ref{tab:conditions} and Fig.~\ref{fig:distribution} rank the five sources of variation. Agreement is highest across seeds (0.754), followed by nearest neighbors (0.671), beans of the same group (0.622), SHAP versus LIME (0.598) and, clearly last, different model families (0.475).

Even the most stable comparison is far from perfect. Retraining the same model replaces on average 1.2 of the five top features, and only 36\% of SHAP seed pairs and 16\% of LIME seed pairs agree on all five. Comparisons between different beans behave as the local-robustness argument of Alvarez-Melis and Jaakkola \cite{alvarez2018robustness} would suggest: nearest neighbors (0.671) and beans from the same group (0.622) agree more than two unrelated beans explained by the same model (0.521). Since the neighbors are drawn from the 40 selected beans only (mean standardized distance 1.32), we regard this comparison as rather coarse.

The result we consider most important concerns the model families. When two of them explain the same bean with the same explainer, they share 0.475 of their top-5 features. This is less than the 0.521 shared by two unrelated beans under one model, and only slightly more than the 0.444 obtained by pairing random explanations from the whole pool, i.e.\ what global feature popularity alone produces. Apart from a few features that almost every model uses for almost every bean, the local explanation therefore depends more on which model was trained than on which bean is being explained. The four models are interchangeable in terms of accuracy (Table~\ref{tab:perf}), but not in what they report as decisive, which is the Rashomon effect \cite{breiman2001two,fisher2019all} at the level of individual explanations.

SHAP and LIME fall in between. For the same model, seed and bean, the two explainers share 0.598 of their top-5 features, with the highest agreement for LR (0.662) and the lowest for the MLP (0.543, Table~\ref{tab:perf}). The choice of explainer thus matters more than the seed but less than the choice of model, in line with the disagreement problem described by Krishna et al.\ \cite{krishna2024disagreement}.

\subsection{Seed Stability per Model}
\label{sec:seed}

\begin{figure}[t]
\centering
\includegraphics[width=.5\columnwidth]{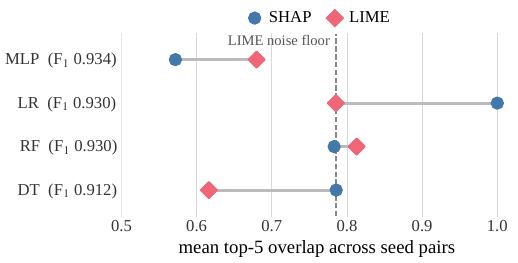}
\caption{Mean top-5 overlap across seed pairs per model and explainer, models ordered by Macro-F$_\text{1}$. The dashed line is the seed overlap of LIME on the deterministic LR model, i.e.\ LIME's sampling noise alone. Values are those of Table~\ref{tab:perf}.}
\label{fig:model}
\end{figure}

Fig.~\ref{fig:model} breaks seed stability down by model and explainer. Because two of the explainers are stochastic (Section~\ref{sec:noise}), these values cannot be compared at face value, and the deterministic LR model is the key to reading them.

Taken literally, Table~\ref{tab:perf} would make LR the model with the most stable explanations, since its SHAP explanations agree perfectly across seeds (1.000). This only confirms that the ten LR models are identical. The more informative number is LR's LIME overlap of 0.785: on an unchanged model, LIME with 5,000 perturbations already replaces about one in five top features from one run to the next. We use this value as the noise floor for LIME.

Measured against this floor, retraining an RF has hardly any effect. Its LIME overlap (0.813) lies at the floor and its exact Tree SHAP overlap (0.783) is similar, which is plausible for an ensemble of 200 trees. The single DT behaves differently depending on the explainer. Tree SHAP gives 0.786, comparable to the RF, whereas LIME drops to 0.616, well below the floor. We attribute this to the piecewise constant shape of a tree, as whether LIME's perturbations cross a split boundary depends on where the boundaries lie, and retraining moves them.

The MLP has the highest Macro-F$_\text{1}$ but the lowest SHAP seed overlap (0.572) and the second-lowest LIME overlap (0.680). Some of the SHAP instability is estimator noise, since Kernel SHAP uses only 100 coalitions per explanation, and the stored outputs do not allow us to separate the two components. The MLP's LIME overlap, however, is also clearly below the noise floor, so retraining does change its local behavior. As has been observed for retrained credit models \cite{lin2025shap}, the more accurate model did not produce the more stable explanations.

Two further observations narrow down what exactly is unstable. First, global rankings, averaged over the 40 beans, are much more stable than local ones. Seed-to-seed Spearman correlations of global SHAP rankings range from 0.81 to 1.00, with top-10 overlaps between 0.84 and 1.00, and for LIME the ranges are 0.79--0.98 and 0.84--1.00. A retrained model thus agrees with its predecessor on which features matter in general, but not necessarily on which features matter for a given bean, and the latter is what an inspector asks about. Second, the instability is not a by-product of changing predictions. Retraining can flip the predicted class of a borderline bean, in which case the two explanations refer to different class outputs. The predicted class of 16 of the 40 beans differs between at least two runs, but within a model this concerns only 3.5\% of seed pairs (506 of 14,400). These pairs agree less (0.486), yet excluding them raises seed stability only from 0.754 to 0.764. In almost all cases, the decision stays the same while the attribution changes.

\subsection{Is Disagreement Explained by Correlated Features?}

\begin{figure}[t]
\centering
\includegraphics[width=.5\columnwidth]{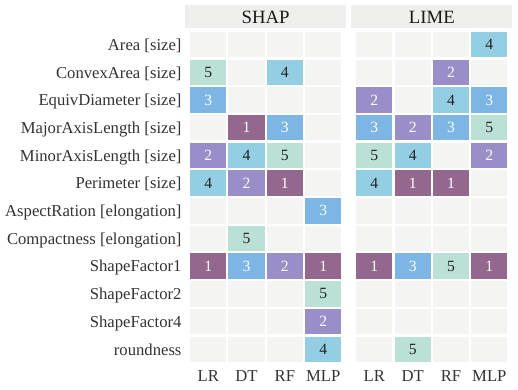}
\caption{Global top-5 features per model and explainer, ranked by mean absolute attribution aggregated over the ten seeds (numbers are ranks; empty cells are not in the top five). Bracketed tags mark the two groups of features correlated at $|r|\ge0.95$. LR: logistic regression, DT: decision tree, RF: random forest, MLP: multi-layer perceptron.}
\label{fig:ranks}
\end{figure}

A plausible explanation for cross-model disagreement is redundancy. If one model uses perimeter and another uses equivalent diameter ($r=0.991$), the two explanations express the same information through different features. Fig.~\ref{fig:ranks} supports this partly. Shape factor~1 appears in all eight global top-5 lists and is ranked first in four, and 26 of the 40 top-5 positions are occupied by features of the size group. Which size feature is chosen varies between models: LR prefers equivalent diameter and minor axis length, the tree models major axis length and perimeter. The MLP under SHAP is an outlier that uses no size feature at all and relies on shape ratios (shape factors~2 and~4, roundness, aspect ratio).

The $J_{\text{group}}$ column of Table~\ref{tab:conditions} tests the redundancy explanation quantitatively. Merging correlated features raises every agreement score, cross-model agreement from 0.338 to 0.487. It raises the baselines just as much, however, because the size group covers six of the 16 features and most explanations touch it. At group level, cross-model agreement for the same bean (0.487) is still no higher than same-model agreement for unrelated beans (0.492). Substitution among redundant size measurements thus explains part of the raw disagreement but not the gap between model families. The models also differ in which \emph{kinds} of shape information they use.

\subsection{Where Are Explanations Least Reliable?}

\begin{table}[t]
\centering
\caption{Mean top-5 overlap by selection group for seed, explainer and model-family comparisons. Groups are ordered by decreasing cross-model agreement; random top-5 sets give 0.3125.}
\label{tab:groups}
\footnotesize
\setlength{\tabcolsep}{3.2pt}
\begin{tabular}{l r c c c}
    \toprule
    Sample group & $n$ & Seed & SHAP--LIME & Cross-model \\
    \midrule
    BOMBAY (correct) & 2 & 0.792 & 0.787 & 0.606 \\
    \rowcolor{gray!10}DERMASON (correct) & 7 & 0.821 & 0.749 & 0.540 \\
    SIRA $\rightarrow$ DERMASON & 8 & 0.758 & 0.602 & 0.526 \\
    \rowcolor{gray!10}BARBUNYA $\rightarrow$ CALI & 7 & 0.793 & 0.579 & 0.518 \\
    DERMASON $\rightarrow$ SIRA & 8 & 0.693 & 0.542 & 0.398 \\
    \rowcolor{gray!10}SIRA (correct) & 8 & 0.710 & 0.486 & 0.376 \\
    \bottomrule
\end{tabular}

\end{table}

Table~\ref{tab:groups} breaks agreement down by selection group. The ordering is the same on all three axes. Bombay and correctly classified Dermason beans have the most stable explanations. Correctly classified Sira beans and Dermason beans predicted as Sira have the least stable ones, with a seed overlap of 0.710 and 0.693, explainer agreement 0.486 and 0.542, and cross-model agreement 0.376 and 0.398. The last two values are close to the 0.3125 of random feature sets.

Different predicted classes do not explain this either. If we restrict the cross-model comparison to pairs in which both models predict the same class, these two groups remain at 0.373 and 0.401. Across all groups, 17\% of cross-model pairs explain different predicted classes, and these agree somewhat less (0.436 vs.\ 0.484).

For practice, this is an unfortunate pattern. Explanations are most stable for a variety such as Bombay, which no model confuses and for which an explanation is hardly needed. They are least stable at the Sira--Dermason boundary, which produces almost half of all errors and where an inspector would most want to know why a bean was assigned to one variety rather than the other. Near a decision boundary, small changes to the model change which features decide, so the explanation of a single prediction there should be treated with caution.

\subsection{Implications for Agricultural Decision Support}

From these results we derive a few recommendations for using SHAP and LIME with seed or grain classifiers. Explanation stability should be reported alongside accuracy, and always relative to a baseline such as unrelated beans under the same model, because Macro-F$_\text{1}$ did not distinguish the four models and the best of them had the least stable explanations. Explanations should also not be carried over from one model family to another, since an explanation from one model says little about what an equally accurate model of another family relies on, even for the same bean.

Where a bean-level explanation is required, aggregating it over several retrained models, for instance by reporting how often a feature appears among the top five, is more reliable than a single run, as the stability of the global rankings shows. Explainer seeds should be fixed per explanation, and a deterministic model is a cheap way of measuring how much variation the explainer itself contributes. Finally, a decision-support system should flag explanations for beans close to a confusable variety, for example by showing how well an explanation agrees across retrained models, because this is where stability was lowest.

\subsection{Limitations}

The study has several limitations. The 40 explained beans were selected purposively and over-represent difficult cases; Bombay in particular is represented by only two beans. Stability values for the full test set are therefore likely higher. All results come from one dataset with one split, and changing the split would add a further source of variation that we do not measure. Seed comparisons for LIME and for the MLP's Kernel SHAP include explainer sampling noise. We bound the LIME component with the deterministic LR control, but the Kernel SHAP component cannot be separated with the stored outputs. Re-running both explainers with a fixed per-explanation seed, and Kernel SHAP with more coalitions or a more sample-efficient estimator \cite{guender2024bodypart}, would separate the two. Top-5 overlap ignores rank order and attribution magnitude within the top five, and the choice $k=5$ affects absolute values. The redundancy groups depend on the threshold $|r|\ge0.95$. Finally, stability is not correctness. We do not measure whether any of the explanations is faithful to the model \cite{adebayo2018sanity,agarwal2022openxai}, only whether it is reproducible.

\section{Conclusion}

We measured how stable SHAP and LIME explanations are for dry bean variety classification across five sources of variation: training seed, nearby inputs, sample group, explanation method, and model family. Four model families reach practically the same accuracy (Macro-F$_\text{1}$ 0.912--0.934), but their explanations do not agree. Retraining a model changes on average one of the five most important features. Two model families explaining the same bean agree less than one model explaining two unrelated beans, and grouping strongly correlated size features does not change this. The most accurate model, the MLP, has the least stable explanations. Agreement is lowest for the Sira and Dermason beans that cause almost half of all errors. Part of the apparent instability is the explainer's own randomness, which a deterministic model allowed us to quantify: LIME alone changes about one in five top features between runs on an unchanged model.

Predictive performance and explanation stability are therefore separate properties, and the second has to be measured, against baselines, before explanations are used to justify decisions on seed lots. Future work should extend this analysis to the full test set and to further crop datasets, separate explainer noise from retraining with fixed per-explanation seeds, vary the data split in addition to the model seed, and combine stability with faithfulness evaluation.

\section*{Acknowledgments}

This research has been partially funded by the Federal Ministry of Education and Research of Germany and the state of North-Rhine Westphalia as part of the Lamarr-Institute for Machine Learning and Artificial Intelligence.

Anthropic Claude Opus 5.5 \cite{anthropic2026opus55} was employed to assist in refining and improving the text throughout all sections of this paper. The authors retain full responsibility for the accuracy, integrity, and originality of the work.

\bibliographystyle{unsrtnat}
\bibliography{bib}

\end{document}